\documentclass[conference]{IEEEtran}
\IEEEoverridecommandlockouts

\usepackage{amsmath,amssymb,amsfonts}
\usepackage{algorithmic}
\usepackage{graphicx}
\usepackage{textcomp}
\usepackage{xcolor}
\def\BibTeX{{\rm B\kern-.05em{\sc i\kern-.025em b}\kern-.08em
    T\kern-.1667em\lower.7ex\hbox{E}\kern-.125emX}}

\usepackage[square,sort,comma,numbers]{natbib}

\begin{document}

\title{A Non-Visual, Ego-Centric Predictive World Model for RoboCup Soccer Games
\thanks{
    \textsuperscript{1}Institute of Cognitive Sciences and Technologies, National Research Council, Rome, Italy

    \textsuperscript{2}Department of Information, Automation, and Management Engineering, Sapienza University of Rome, Italy

    \textsuperscript{3}AlmaAI, University of Bologna, Italy

    This work has been funded by the Italian National PhD Program on Artificial Intelligence run by Sapienza University of Rome in collaboration with the Italian National Council for Research, and by the Italian PNRR MUR project PE0000013-FAIR.
}
}

\author{
Francesco Petri\textsuperscript{1, 2},
Charlotte Primiceri\textsuperscript{2},
Emanuele Musumeci\textsuperscript{2},
Vincenzo Suriani\textsuperscript{2},
and Aldo Gangemi\textsuperscript{1, 3}
}

\maketitle

\begin{abstract}
Robots in the real world need to make decisions in a chaotic environment, sometimes so quickly that they cannot afford the processing time of a large or remote reasoner. In this work, we present a small predictive world model that works on Cartesian coordinates rather than raw images, which significantly lowers its requirements for running locally on robot hardware. We apply this model to the domain of RoboCup Humanoid Soccer games, generating a varied dataset by integrating data from game footage and robot logs and converting it to the robot's subjective reference frame. We perform some preliminary experiments, reporting a mean prediction error of less than 1 meter.
\end{abstract}


\begin{figure*}[tbp]
    \centerline{\includegraphics[width=\textwidth, angle=0]{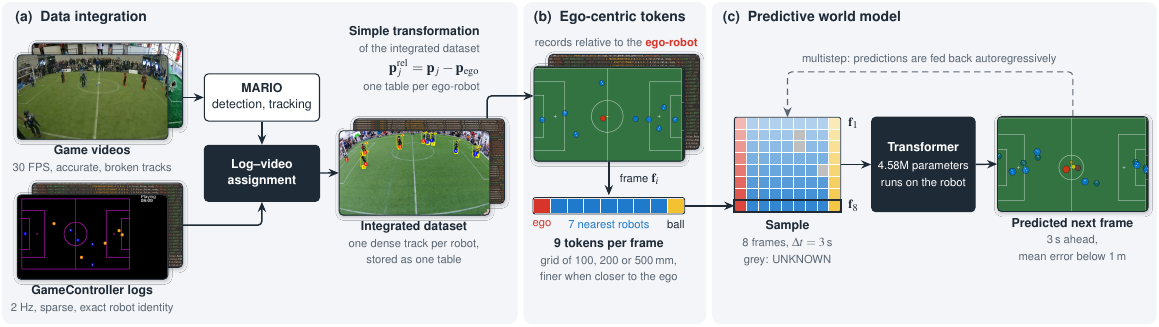}}
    \caption{An overview of our approach: (a) data integration with video and log data, (b) transformation to ego-centric coordinates, and (c) Transformer-based world model.}
    \label{fig:pipeline_overview}
\end{figure*}

\section{Introduction}

As humanoid robots gain more and more footing into the real world, it is important that they are equipped with the capabilities necessary to handle a chaotic environment, where other entities behave unpredictably and decisions need to be taken quickly, without having to wait for the latency of a large, off-board reasoning model. Predictive world modeling promises to provide a vision of the likely future, and thus the power to anticipate it while reasoning. We present a lightweight world model architecture designed to run locally on any robot with acceleration hardware available while keeping a minimal footprint on the robot's computational resources.

Contrary to recent literature, which is focused on generalist models working on directly image data, we design an architecture that works on Cartesian coordinates, which are assumed to come from the robot's already-existing vision system. Although this makes the use cases pretty narrow, the specialization enables a great reduction in the number of parameters, thus satisfying the objective of a lighter model.

We develop an application in the environment of RoboCup Soccer, specifically the Humanoid Soccer League and the former Standard Platform League. The game of soccer presents many of the problems of interest for most real-world applications: a dynamic environment, other unpredictable agents actively working with or against the robot, and a real-time scenario requiring fast decision making. Furthermore, the community has collected plenty of data pertaining the games, both in the form of video recordings and of logs from the robots, thus creating the ideal conditions for analysis.

Fig. \ref{fig:pipeline_overview} shows a summary of our methodology, which we present in the rest of this paper. We begin with a brief overview of the recent literature about world models. Then we detail our data collection methodology, including a data integration procedure to combine two sources of data with complementary strengths and weaknesses into one dataset that takes the best of both. Then we introduce our world model and explain how we use this data to train it. Finally, we report on our preliminary experiments, which achieve a mean prediction error of less than $1$ meter on the test set.

\section{Related Work}

Research on the world modeling problem has gained increased momentum in the recent years.
A key goal in this field is to create a highly accurate model of the world, allowing an agent to simulate the environment's future state. With this ability, the agent could foresee upcoming events or predict the outcomes of its actions before taking them.
This ability is of particular utility within the domain of reinforcement learning, as it facilitates the agent's capacity to act and learn within its own simulated environment, thereby reducing the necessity to interact with the real environment.
The Dreamer algorithm~\citep{dreamerv2:hafner2021iclr} has been influential in this area, including robotic applications \citep{wm-in-robotics:wu2022corl}, where real-world interactions risk damaging costly equipment and incurring significant time expenses.
Other reinforcement learning approaches include methods rooted in causal discovery and reasoning \citep{yu2023ijcai}, which focus on developing a causal model of the environment.
These methods enhance the agent's understanding of its interactions with the world and can even offer explanations for the agent's actions.

A considerable body of research has been dedicated to the analysis of Transformer-based approaches, given their demonstrated efficacy in a range of tasks and their notable sample efficiency in addressing this specific problem \citep{micheli23, robine2023iclr, slotformer:wu23, spartan:lei2024arxiv}.
Many recent works have built advancements on top of the core architecture. Some are based in prediction paradigms such as latent-only prediction \citep{fan2026prospect} and multi-token prediction \citep{zhong2026multitoken}, while others focus on enhancing the training data, such as by synthetic generation of negative samples \citep{yan2026adr1}. We experiment with the second type, working on a dataset that mixes data from an external camera and from the robots' own observations and localization.

Other works move even further, exploring entirely different neural architectures compared to the standard Transformers.
For example, this is the case of State Space Models (SSM), and in particular their recurrent version (RSSM). This sequence model, which is based on principles from control theory, has already been shown to have certain advantages over Transformers, in particular with regard to high inference efficiency and great memory capacity. They achieve similar levels of performance while not suffering from the quadric memory cost notoriously afflicts Transformers~\citep{mamba:gu2024colm, s4:deng2023nips}. Retentive networks \cite{sun2023retnet, cohen2026simuluscombiningimprovementssampleefficient} represent a different non-Transformer approach that achieves a similar goal, with a focus on a mechanism that can be formalized in multiple ways to enable efficient training and inference at the same time.

Finally, concept of mechanistic world models \citep{posner2026observationinsightmechanisticworld} is also noteworthy, which aim to go beyond pure prediction by autonomously constructing representations of reusable mechanisms that explain the observations.

\section{RoboCup Games Dataset}

\subsection{Data collection}

Our data comes from two sources: \textbf{videos} are recorded from a static camera at the edge of the field and capture most of the playing area with a wide angle, while \textbf{logs} are collected from the periodic reports of the robot players to the \textit{GameController}, i.e. the referee's computer which manages the flow of the game. 

From the videos, we detect and track the robots and the ball via the MARIO vision tracking system \citep{bloisi2022mario, petri2026llmbasedautomaticsportscastsolution}. Since the videos are recorded at 30 FPS from a reliable point of view, this data is dense and accurate. We assume no special information or access to the cameras is available. In particular, the camera calibration is performed manually in the MARIO system itself by relying on identifiable landmarks in the field lines and providing initial guesses for the intrinsic parameters. MARIO's robot detection can locate the players quite accurately, but due to multiple factors including occlusions and the wide field of view, its tracking module tends to produce short, broken-up tracks which often last only for a few seconds, thus resulting in thousands of tracks despite only there being a handful of robots on the field.

The logs contain the robots' reported position, which each robot calculates based on its own localization. They also provide information on the current state of the game, enabling us to distinguish between actual gameplay and different preparation phases. The logs are publicly released after each competition through the league's communication channels. We assume no special access to the robot itself or any other logs it might have made. Since the rules require the robots to send 2 reports per second, this data is quite sparse, and it is also potentially subject to localization errors on the robot's part. However, robots identify themselves in their reports via the unique pair (team ID, player ID), which provides perfect information for organizing the log data into one track per robot.

\subsection{Data integration}

In the previous subsection we have identified two data sources with complementary strengths and weaknesses: video detections are dense and accurate but suffer from subpar tracking and occlusion, logs have perfect track identification but are sparse and may be affected from localization errors. We devise a data integration procedure to have each data source shore up the other's weaknesses, letting their combined strengths shine brighter.

The backbone of our data integration lies in one-to-one assignments between ``log-robots'' and ``video-robots''. On each frame where there are unassigned log-robots, we determine the candidate video tracks for each log-robot known to be playing on the field at the time. The candidate tracks are those that are not assigned to other log-robots and are within a maximum distance threshold from the log-robot. This threshold increases depending on how long the log-robot has gone without an association and on a pre-determined estimate of the robot's maximum speed. This allows a recent track to be recovered locally and a longer absence to be searched more broadly.

After all sets of candidate tracks are determined, assignments are calculated simultaneously as a linear assignment problem. The cost is based on the cumulative Euclidean distance between the log-robot and the video-robot over a short time window. Future samples receive decreasing weight and are normalized for the number of available samples, so a short disappearance or an unavailable future observation does not receive an automatic penalty. The modified Jonker–Volgenant algorithm\cite{crouse2016-lsa-solution-algorithm} is used to resolve the problem.

The association between a log-robot and a video-robot is permanent until the robot is removed from the field, the video track expires, or positional inconsistencies indicate a tracking error. Unfortunately, the latter case is unlikely but not entirely impossible due to all robots looking the same, so a reassignment can be triggered when a different video track provides a substantially better match for the log-robot.

We also include a rule-based system to detect and handle one important localization issue, where the symmetry of the field tricks a robot into believing it is located in the diametrically opposite position to the ground truth.

The final result is a dataset where, for each video frame, each log-robot that is currently playing registers the position of the associated video trace, if available, or falls back to the position from the most recent log entry otherwise. The ball is tracked only from MARIO detections, since logs ball estimates are derived from each robot’s local observation and are prone to inconsistencies. Improving this may be of interest in future work.

Thus, we get a set of consistent tracks where the identification comes from the robot logs, which match 1:1 with the actual robots that played the game, and the position data uses the accurate detections from the video whenever they are available, while the sparse log data come in only to cover for momentary gaps.

\section{Method}

\begin{figure*}[tbp]
    \centerline{\includegraphics[width=\textwidth, angle=0]{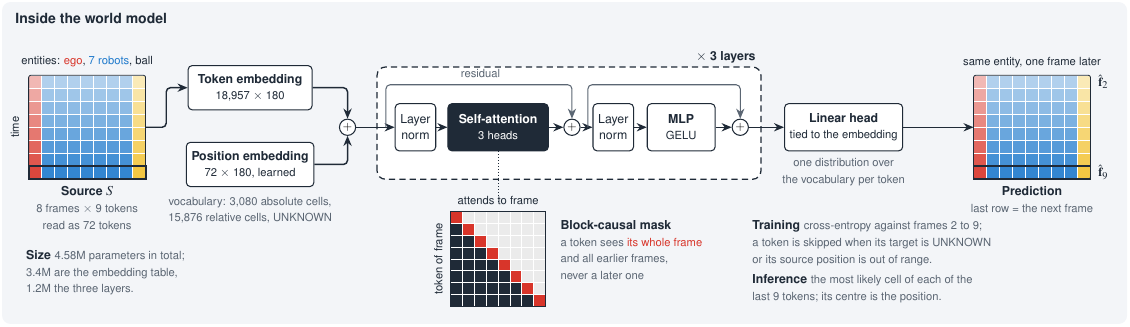}}
    \caption{Detailed architecture of the world model.}
    \label{fig:architecture}
\end{figure*}

We design the world model architecture as a Transformer-based sequence model. We design it to run on-board on a robot, so the world state is assumed to be expressed in an ego-centric view relative to the robot itself. Since all video processing is done in the dataset construction stage, described in the previous section, the world model works exclusively in Cartesian coordinates. This enables us to avoid committing computational resources to further vision pipelines or image tokenization, under the assumption that the robot is already doing work to process its perception into a model of the environment for other purposes (such as path planning). As a result, we can keep the number of parameters relatively low (4.58M), and the model can be reasonably expected to fit inside a robot alongside with the other concurrent processes required to play soccer, most notably other neural networks required for perception. The architecture of the world model as a whole, which includes implementation details of the Transformer, is illustrated in Fig. \ref{fig:architecture}.

\subsection{Tokenization}

We employ a custom tokenization strategy tailored to our use case, where absolute and relative positions each use their own disjunct set of tokens to reflect their different natures and precision requirements.

The absolute position of the \textit{ego-robot}, expressed in the reference frame of the field where $(0,0)$ indicates the center, is discretized according to a $200 \times 200 \ mm$ grid, bounded by the dimensions of the largest field featured in the dataset ($14 \times 9 \ m$ in the following experiments). Each cell in the grid corresponds to a token, and more tokens are allocated to represent positions that exceed one or both bounds.

\begin{figure}[tbp]
    \centerline{\includegraphics[width=0.45\textwidth, angle=0]{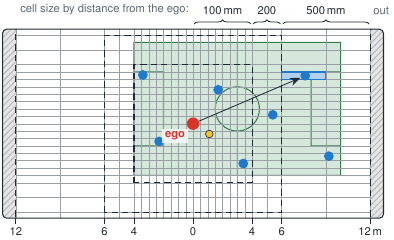}}
    \caption{Tokenization of relative positions, with adaptive precision depending on the distance from the ego-robot.}
    \label{fig:tokenization_grid}
\end{figure}

The relative positions of the other objects are discretized into a grid of variable precision, depending on their distance from the \textit{ego-robot}: $100 \ mm$ for objects closer than $4 \ m$, $200 \ mm$ for objects between $4$ and $6 \ m$, $500 \ mm$ for objects between $6$ and $12 \ m$. Objects further away than $12 \ m$ are considered irrelevant to the \textit{ego-robot} and are assigned a set of ``out-of-bounds'' tokens. This is intended to reflect the idea that the perceptions of the ego-robot become less reliable with further objects. This scheme is presented visually in Fig. \ref{fig:tokenization_grid}.

\subsection{Data samples}

Our design principle is to design a predictive model that could run on a robot player and inform its decisions. For this reason, we decide to work on data that is expressed in the reference frame of a single robot, which we call the \textit{ego-robot}. The integrated dataset presented above provides time-dense traces for robots and balls all in the field's reference frame, as though they were observed by an external point of view, so an extra data shaping step is required. For each game and for each robot, we generate a set of frames where we treat that robot as the \textit{ego}, the only object whose position is expressed in field coordinates, while all other robots and the ball are relative to the \textit{ego-robot}.

The training and test samples are short, sparse-time traces extracted from this dense data. Starting from a given point in time, we take one frame every $\Delta t = 3$ seconds until we get a sequence of $N = 9$ frames. We use sparse time so that the model learns meaningful changes in the state of the entities, particularly due to the discrete grid resulting from the tokenization. The sequence can be shorter than the nominal duration if the data terminate before then, but in this case a minimum duration limit is enforced. We note the frame sequence as $[\mathbf{f}_1, ..., \mathbf{f}_N]$.

Each sample then consists of two subsequences taken from the above: the source sequence $S = [\mathbf{f}_1, \mathbf{f}_2, ..., \mathbf{f}_{N-1}]$ and the target sequence $T = [\mathbf{f}_2, \mathbf{f}_3, ..., \mathbf{f}_N]$. Each frame is made of a sequence of tokens: $\mathbf{f}_i = [x_i^1, ..., x_i^K]$. Within each frame, the first token is dedicated to the position of the \textit{ego-robot}, the next $R = 7$ tokens represent the relative positions of that many other robots, and the last token is the ball's relative position. Thus a frame always contains $K = R + 2$ tokens. The other robots are determined at the beginning of the sample and are always in the same position in the frame throughout the sample: this is possible due to the data integration providing perfect identification for the robots from their logs. If there are more than $R$ other robots at the beginning of the sample, the ones closest to the \textit{ego-robot} are selected. If there are less, or if the trace for any entity gets interrupted, invalid positions in the sequence are filled with a special UNKNOWN token. The meaning of a trace interruption depends on the object type: for a robot, it means it stopped playing, most likely due to a penalty, while for the ball, the most likely event is that it is no longer perceived in the video. No replacement entity is brought in in the middle of the sample in this case.

\subsection{Inference and Loss}

The training objective to be minimized is the cross-entropy \citep{mao2023crossentropylossfunctionstheoretical} between the prediction $f(S) = [\hat x_2^1, ... \hat x_2^T, \hat x_3^1, ..., ..., \hat x_N^T]$ and the target $T = [x_2^1, ..., x_2^T, x_3^1, ..., ..., x_N^T]$.

The prediction is made with a block-causal mask in place \cite{pmlr-v267-dedieu25a-block-casual-mask} so that each token is guaranteed to get access to all other tokens of its frame, even those that are positioned after it in the sequence. This ensures that, for example, the ego-robot can attend to the positions of the other robots and the ball in the same frame. As usual with a causal mask, each token also sees all previous frames and does not see future frames.

We put two exclusion rules in place that leave a pair $(\hat x_i^j, x_i^j)$ out of the error calculation: the pair is excluded if the target token is UNKNOWN, and the pair is also excluded if the corresponding source token $x_{i-1}^j$ denotes an out-of-bounds position, whether absolute or relative. The first rule is a direct consequence of the UNKNOWN token's role as padding for data that is absent from the sample. The second rule is born from the consideration that ``out of bounds'' is an indeterminate state that could be any distance away from the bound itself, which gives no information to predict when or how the object could return in bounds. That said, predicting an in-bounds entity going out of bounds is a valid prediction, which is why the out-of-bounds exclusion is checked on the source token.

\section{Experimental Results}

In this section we present our preliminary experiments with the world model presented above in the environment of RoboCup games. Although the work is still in progress, we achieve some promising results on the 1-step prediction task.

\subsection{Experimental setup}

We construct a dataset derived from 16 RoboCup games. To provide a variety of environmental conditions, 8 of these games were played with NAO robots on a $9 \times 6 \ m$ field in 2023 and 8 with Booster K1 robots on a $14 \times 9 \ m$ field in 2026. The maximum team size is 5 in both cases, though often there are less than 10 robots on the field due to the temporary removal of penalized players. The duration of the game is also the same in both competitions.

We train our world model on 10 of these games, reserving the other 6 for the test set. In total, this corresponds to approximately 200 minutes of game footage. The test set was selected so that, for each of the two robot types, all games featuring an arbitrarily-chosen team would be removed from the training set. This ensures that each test sample includes play patterns that were not observed in training.

\subsection{Quantitative evaluation}

\begin{figure}[tbp]
    \centerline{\includegraphics[width=0.45\textwidth, angle=0]{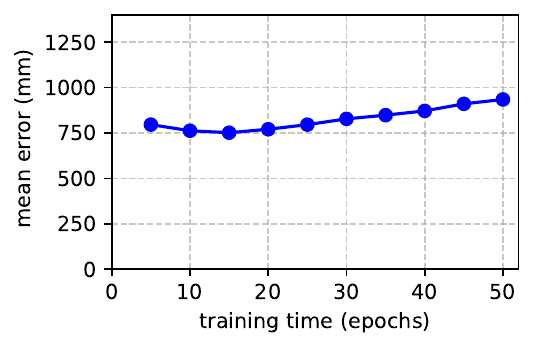}}
    \caption{Evolution of the mean error on the test set.}
    \label{fig:results_field_mean}
\end{figure}

For evaluation, we calculate the mean error between predictions and targets in the reference frame of the field over the whole test set. Since predictions are generated as tokens, they use the center of the corresponding grid cell for this calculation. Target positions are taken as they are from the dataset. We report the final error at the end of training and the best result achieved during the process in Table \ref{tab:results}, including the both the absolute measure and the relative ratio to the robots' shoulder-to-shoulder width \cite{naodatasheet} \cite{k1datasheet} to contextualize it better. Fig. \ref{fig:results_field_mean} shows the same error measured throughout the training process.

In these preliminary experiments, we achieve an error of under $1$ meter. Given the dynamic nature of soccer as a game, we consider this sufficiently precise to inform some high-level tactical decisions such as which general direction to move or pass the ball to.

\begin{table}[tbp]
    \caption{Mean error on the test set}
    \begin{center}
        \begin{tabular}{|c|c c|c|}
            \hline
             & Final & Best & \textit{robot} \\
             & (epoch 50) & (epoch 15) & \textit{width (mm)} \\
            \hline
            Mean error (mm) & 934.63 & 751.54 & \\
            Relative to NAO & 3.39 & 2.73 & \textit{275} \\
            Relative to K1 & 2.33 & 1.88 & \textit{400} \\
            \hline
            \end{tabular}
        \label{tab:results}
    \end{center}
\end{table}

\subsection{Multistep prediction}

We also test the ability of the model to make longer-term predictions by continuing to generate predictions autoregressively over multiple time steps. Each time step is $\Delta t = 3$ seconds, the same as the data the model was trained on. We provide the model with a conditioning sequence of $8$ frames, and then we have it generate the next $5$ steps. Finally, we compare the predictions with the true continuation of the source sequence.

\begin{figure}[tbp]
    \centerline{\includegraphics[width=0.45\textwidth, angle=0]{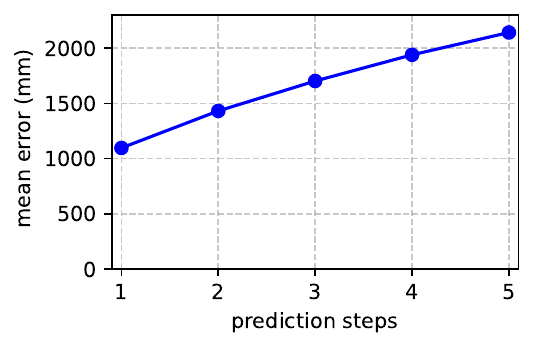}}
    \caption{Mean error in multistep prediction.}
    \label{fig:results_field_mean_multistep}
\end{figure}

We test on the final trained model (the last point in Fig. \ref{fig:results_field_mean}) and report the mean error by prediction step in Fig. \ref{fig:results_field_mean_multistep}. The error at $1$ step is coherent with the other experiment, then we notice an increase the further we go into the future. This is to be expected, as the world model was designed for short-term predictions, and it was not trained with an objective of more than $1$ time step. We expect a multi-token prediction training would make the model more robust to different time horizons, however.

\subsection{Limitations}

Although these initial experiments show some promising results, we acknowledge a number of limitations that we plan to address.

Looking at Fig. \ref{fig:results_field_mean}, we notice an upwards trend in the error after an initial decrease. This suggests that the world model may be likely to overfit the training data the longer it trains. Throughout our previous experiments, setting a smaller Transformer size and including multiple robot types in the dataset have already helped reduce this effect. As a next step, we are going to investigate possible underlying causes to find a more definitive solution.

We can make an additional note regarding the range of possible applications of this method. Although working on Cartesian coordinates rather than images allows to make a much smaller and simpler world model architecture, this requires a means to detect and locate objects of interest with high precision and reliably track them over time. We achieve this result by integrating video data and log data, but porting this exact approach to other contexts would be limited to situation where similar information about the robots' internal state is available.

\section{Conclusion}

In this work, we have presented a predictive world model for objects represented in Cartesian coordinates. Objects are modeled relative to the main \textit{ego-robot}, so the model can be run locally on the robot itself and work with the robot's already existing perceptions without requiring any additional visual processing itself. We also outlined a data integration pipeline to produce a suitable dataset out of available data sources in RoboCup soccer games by combining video sources with accurate detection but mediocre tracking with logs providing perfect identification for the robot players.

By approaching the world modeling problem in numeric coordinates rather than image space, our model manages to achieve a rather precise prediction (error of about 1 meter) with a very small number of parameters, enough to potentially run locally on a robot with acceleration hardware.

Our model also shows signs of generalization abilities in two different regards: with respect to different robot models, since the training data features games played with NAO and with Booster K1, whose characteristics are nothing alike; and with respect to different team tactics, since the test dataset was specifically structured so that each sample features at least one team not included in the training data.

\subsection{Future work}

Our preliminary results certainly have the potential for improvement in different ways, besides resolving the overfitting problem we have outlined in the previous section.

Taking inspiration from recent literature, we are interested in studying whether some of the more innovative prediction-based variants cited as related work can help in our use case. We are also going to investigate the comparative benefits of SSMs and RetNet as alternatives to Transformers, particularly if they can help make consistent predictions further into the future.

The evaluation can be made more robust by means of a data augmentation with respect to the dataset, comparing the performance of the integrated dataset with that of either data source in isolation.

Finally, we note that the core of this approach is general enough that it could be applied to other contexts where a robot needs a powerful but lightweight predictive model, so after using RoboCup as a testbed we will work on a more general version.

\section*{Acknowledgment}

The authors would like to thank fellow RoboCup HSL teams Berlin United, Ruhrbot Devils, and Whirlwind Amsterdam for providing the raw video data for this work.

\bibliography{mybibfile}

\end{document}